\documentclass[10pt,twocolumn,letterpaper]{article}

\def\confName{CVPR}
\def\confYear{2027}

\newcommand{\paperTitleShort}{LaCRoS}
\newif\ifmock \mockfalse
\newif\ifwithsupp \withsupptrue
\newcommand{\paperTitle}{What's in a Sign Token? Designing Motion Tokens\\for Multilingual Sign Language Generation}

\def\authorBlock{
    Alexandre Symeonidis-Herzig\hspace{0.6cm}
    Ozge Mercanoglu Sincan\hspace{0.6cm}
    Richard Bowden \\[0.2cm]
    CVSSP, University of Surrey, United Kingdom\\
    \small{\texttt{\{a.symeonidisherzig, o.mercanoglusincan, r.bowden\}@surrey.ac.uk}}
}

\newif\ifreview 
\newif\ifarxiv \newcommand{\arxiv}{\arxivtrue}
\newif\ifcamera 
\newif\ifrebuttal 

\arxiv

\PassOptionsToPackage{table}{xcolor}

\ifreview \usepackage[review]{cvpr} \fi
\ifrebuttal \usepackage[rebuttal]{cvpr} \fi
\ifarxiv \usepackage[pagenumbers]{cvpr} \fi
\ifcamera \usepackage{cvpr} \fi

\usepackage{graphicx}
\usepackage{amsmath}
\usepackage{amssymb}
\usepackage{bm}
\usepackage{booktabs}
\usepackage{times}
\usepackage{microtype}
\usepackage{caption}
\usepackage{subcaption}
\usepackage{float}
\usepackage{placeins}
\usepackage{stfloats}
\usepackage{enumitem}
\usepackage{tabularx}
\usepackage{multirow}
\usepackage{adjustbox}
\usepackage{xstring}
\usepackage{xspace}
\usepackage{url}
\usepackage{pifont}
\usepackage{xcolor}
\usepackage[hang,flushmargin]{footmisc}
\usepackage[nolist]{acronym}
\usepackage[normalem]{ulem}
\usepackage{algorithm}
\usepackage{algpseudocode}

\ifcamera \usepackage[accsupp]{axessibility} \fi

\newcommand{\nbf}[1]{{\noindent \textbf{#1.}}}
\newcommand{\secspace}{\vspace{0pt}} %
\ifarxiv  \fi

\newcommand{\todo}[1]{{\textcolor{red}{[!#1!]}}}

\ifmock\renewcommand{\todo}[1]{}\fi

\newcommand{\draft}[1]{{\textcolor{blue}{#1}}}

\definecolor{reviewblue}{RGB}{0, 70, 200}
\definecolor{delred}{RGB}{215, 0, 0}

\newcommand{\delcref}[1]{Sec.}
\newcommand{\delac}[1]{#1}
\newcommand{\delacp}[1]{#1s}
\newcommand{\delref}[1]{??}
\AtBeginDocument{\let\origcite\cite}
\newcommand{\delcite}[1]{\mbox{\origcite{#1}}}
\newcommand{\delplain}[1]{#1}
\newcommand{\delgobble}[1]{}
\DeclareRobustCommand{\del}[1]{{\color{delred}\let\cite\delcite \let\cref\delcref \let\Cref\delcref \let\ref\delref \let\eqref\delref \let\sref\delref \let\mref\delref \let\ac\delac \let\acp\delacp \let\draft\delplain \let\todo\delplain \let\footnote\delgobble \sout{#1}}}

\newcommand{\R}[1]{{%
    \textbf{%
        \ifstrequal{#1}{1}{\textcolor{red}{R#1}}{%
        \ifstrequal{#1}{2}{\textcolor{blue}{R#1}}{%
        \ifstrequal{#1}{3}{\textcolor{magenta}{R#1}}{%
        \ifstrequal{#1}{4}{\textcolor{teal}{R#1}}{%
                           \textcolor{cyan}{R#1}%
        }}}}%
    }%
}}

\newcommand{\reals}[1]{\mathbb{R}^{#1}}

\newcommand{\stream}{c}

\providecommand{\onedot}{.}

\definecolor{chBody}{HTML}{0072B2}
\definecolor{chLHand}{HTML}{E69F00}
\definecolor{chRHand}{HTML}{D55E00}
\definecolor{chFace}{HTML}{009E73}
\definecolor{chFixed}{HTML}{8C8C8C}

\newcommand{\mref}{\ref}
\newif\iffoldsupp \ifarxiv\foldsupptrue\fi \ifwithsupp\foldsupptrue\fi
\iffoldsupp \newcommand{\sref}{\ref}
\else \usepackage{xr-hyper}\newcommand{\sref}[1]{\ref{S-#1}} \fi

\definecolor{cvprblue}{rgb}{0.21,0.49,0.74}
\ifcamera
  \usepackage[breaklinks,colorlinks,allcolors=cvprblue]{hyperref}
\else
  \usepackage[pagebackref,breaklinks,colorlinks,allcolors=cvprblue]{hyperref}
\fi

\title{\paperTitle}
\author{\authorBlock}

\begin{document}

\twocolumn[{%
\renewcommand\twocolumn[1][]{#1}%
\maketitle
\begin{center}
    \captionsetup{type=figure}
\includegraphics[width=\textwidth]{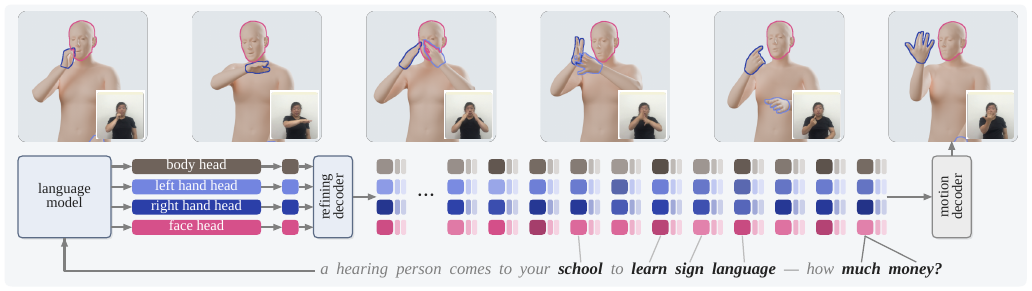}
\captionof{figure}{
\textbf{\paperTitleShort{}, \underline{La}rge-scale, \underline{C}ross-lingual, \underline{R}esidual t\underline{o}ken\underline{S}.}
Good sign tokens are predictable from text, not merely faithful to the motion.
From a sentence, the language model writes only one coarse code per segment for the body, each hand, and the face, and a refining decoder adds two levels of detail.
An alignment loss ties the coarse codes to the words of the sentence (lines), without glosses or a separate text encoder.
With the same language model, 3D pose data, and back-translation models, one \paperTitleShort{} model outperforms prior tokenizers in American, Chinese, and German Sign Language, and improves further with a larger language model and pre-training on 1.55 million clips.
}
\label{fig:teaser}

\end{center}
}]

\begin{acronym}

\acro{sl}[SL]{sign language}
\acro{slp}[SLP]{Sign Language Production}
\acro{slg}[SLG]{Sign Language Generation}
\acro{slr}[SLR]{Sign Language Recognition}
\acro{slt}[SLT]{Sign Language Translation}
\acro{nmf}[NMF]{Non-Manual Feature}
\acro{asl}[ASL]{American Sign Language}
\acro{dgs}[DGS]{German Sign Language}
\acro{csl}[CSL]{Chinese Sign Language}
\acro{bsl}[BSL]{British Sign Language}

\acro{segfsq}[SegFSQ]{Segment FSQ-VAE}
\acro{mst}[MST]{Motion Segmentation Transformer}
\acro{ctpe}[CTPE]{Continuous-Time Positional Encoding}
\acro{utc}[UTC]{Unmasking with Temporal Checkpoints}

\acro{vq}[VQ]{Vector Quantization}
\acro{fsq}[FSQ]{Finite Scalar Quantization}
\acro{rvq}[RVQ]{Residual Vector Quantization}
\acro{vae}[VAE]{Variational Autoencoder}
\acro{vqvae}[VQ-VAE]{Vector-Quantized Variational Autoencoder}
\acro{ste}[STE]{Straight-Through Estimator}
\acro{bpe}[BPE]{Byte-Pair Encoding}

\acro{lm}[LM]{Language Model}
\acro{llm}[LLM]{Large Language Model}
\acro{mdlm}[MDLM]{Masked Diffusion Language Model}
\acro{cnn}[CNN]{Convolutional Neural Network}
\acro{gan}[GAN]{Generative Adversarial Network}
\acro{ema}[EMA]{Exponential Moving Average}
\acro{pi}[PI]{Proportional-Integral}

\acro{3dmm}[3DMM]{3D Morphable Model}
\acro{lbs}[LBS]{Linear Blend Skinning}

\acro{dtw}[DTW]{Dynamic Time Warping}
\acro{jpe}[JPE]{Joint Position Error}
\acro{vpe}[VPE]{Vertex Position Error}
\acro{pa}[PA]{Procrustes Alignment}
\acro{fid}[FID]{Fr\'echet Inception Distance}

\acro{nlp}[NLP]{Natural Language Processing}
\acro{sota}[SOTA]{state-of-the-art}
\acro{gpu}[GPU]{Graphics Processing Unit}

\end{acronym}

\begin{abstract}
\noindent Token-based \ac{slg} translates text into discrete codes of 3D sign motion with a language model, so the tokens bound what it can sign.
Detailed tokens keep the handshapes and facial expressions that carry meaning but are hard to predict from text, whereas coarse tokens are easy to predict but lose this detail.
We argue that a good sign token is not the one that reconstructs motion best, but one a language model can predict from text.
We present \paperTitleShort{}, whose tokens split into a coarse code, written by the language model and aligned with the words of the sentence, and two refining levels added by a small decoder.
The alignment uses the input embeddings of the language model, so it needs no glosses or separate text encoder, and one model serves American, Chinese, and German Sign Language.
With the same language model, 3D pose data, and back-translation models, \paperTitleShort{} outperforms prior tokenizers on How2Sign, CSL-Daily, and Phoenix-2014T, and participants of a user study judge its signing closer to the reference in 74\% of comparisons.
Ablations support our premise, as more refining levels improve reconstruction but lower generation.
To our knowledge, we also present the first controlled scaling study of token-based \ac{slg}, where generation improves up to three billion parameters and pre-training on 1.55 million clips adds further gains.
\end{abstract}

\secspace
\section{Introduction}
\label{sec:intro}

Sign languages are natural languages with their own grammar, the primary languages of more than 70 million Deaf people~\cite{unitednations2026signday}, and they convey meaning through the hands, body, and face together~\cite{sandler2012phonological}.
Most written content is never translated into sign language, so \Acf{slg}, the automatic translation of spoken-language text into sign language, could help make the world more accessible.
Recent systems follow a text-to-motion generation paradigm~\cite{zhang2023t2mgpt,jiang2023motiongpt,guo2024momask}: a tokenizer turns 3D motion into discrete codes, and a pre-trained language model extended with these codes generates sequences of motion tokens from a source sentence~\cite{zuo2025soke,symeonidisherzig2026m3t,zuo2026madis,li2026signgpt}.
The language model can only write what these tokens express.
A sign token therefore must meet two requirements.
It must keep the handshape, hand orientation, location, movement, and facial expression that make up a sign~\cite{sandler2012phonological}, since a code that blurs two handshapes or misplaces the arm loses this detail for good, yet it must stay simple enough for the language model to predict from text.

Existing tokenizers trade one demand against the other.
Many encode each part of the body model with its own codebook~\cite{zuo2025soke,symeonidisherzig2026m3t,zuo2026madis,liu2026srvq}, while others encode all parts in one stream~\cite{liu2026unisltp,wu2026serv}.
Part-wise tokenizers follow the parameter groups of the SMPL-X body model~\cite{pavlakos2019expressive}, which split the shape of the hand from the orientation of its palm, although a sign depends on both together~\cite{sandler2012phonological}.
Residual quantization adds levels of codes that improve reconstruction~\cite{guo2024momask}, but each level is one more code to write, by the language model~\cite{liu2026unisltp} or a second model~\cite{liu2026srvq}, and the added levels do not make the coarse codes easier to predict from text.
Supervision from text makes codes easier to predict, but glosses, a written label for a sign, are costly and missing for most datasets, an external text encoder adds a separate model~\cite{liu2026unisltp,wu2026serv,liu2026srvq}, and aligning whole sentences~\cite{li2026signgpt} does not learn which segment expresses which word.

We argue that a good sign token is not the one that reconstructs motion best, but one a language model can predict from text.
We present \paperTitleShort{} (Fig.~\ref{fig:teaser}), a multilingual \ac{slg} model built on \textbf{La}rge-scale, \textbf{C}ross-lingual, \textbf{R}esidual t\textbf{o}ken\textbf{S}.
It divides the work between two models: the language model writes a coarse code that carries the motion, and a small refining decoder~\cite{lee2022rqvae} writes two further levels that add detail.
The tokenizer codes each short segment separately for the body, each hand, and the face, and codes each wrist with its hand, so one code holds both the shape of the hand and its orientation.
Quantizer dropout trains the coarse codes to carry the motion on their own, which lets the language model write them alone.
An alignment loss~\cite{cheng2023cico} ties only the coarse codes to the words of the sentence in the input embeddings of a multilingual language model, so it needs no glosses or separate text encoder, and one tokenizer and language model serve multiple sign languages.

The impact of token design is challenging to compare between published results, as prior methods also differ in their 3D reconstructions (the 3D body poses recovered from the sign videos), their language models, and the back-translation models that score generated motion by translating it back into text.
To measure what the tokens contribute, we hold everything else fixed in a shared protocol.
On How2Sign, CSL-Daily, and Phoenix-2014T, we retrain prior systems on shared 3D pose data, pair their tokenizers~\cite{zuo2025soke,symeonidisherzig2026m3t,wu2026serv} and the core elements of each method with the same Llama~\cite{grattafiori2024llama3} language model, and score all of them with the same back-translation models.
With the same one-billion-parameter Llama, \paperTitleShort{}-1B outperforms every baseline in all three languages.
The baselines themselves score higher on this language model than on their original ones, so the lead of \paperTitleShort{} does not come from the stronger language model alone.
In ablations, more refining levels let the tokenizer encode and decode motion more faithfully, yet the signing that the language model generates from text gets worse.
The alignment loss does the opposite, improving the generated signing without making the decoded motion less faithful.

Prior token-based \ac{slg} methods train one language-model size on small benchmark datasets.
We scale both the pre-trained language model and the training data with the tokenizer design and training recipe fixed, which, to our knowledge, no prior token-based \ac{slg} method has done.
Generation improves from one to three billion parameters and saturates at eight.
\paperTitleShort{}-3B with pre-training on 1.55 million clips reaches 4.71, 11.9, and 13.5 back-translation BLEU-4.
In a user study, participants judge the signing of \paperTitleShort{}-3B with pre-training closer to the reference than that of prior baselines in 74\% of comparisons.
Our contributions are as follows.
\begin{itemize}[nosep,leftmargin=*]
    \item Residual sign tokens whose coarse codes alone are aligned with words in the language model's own input embeddings, without glosses or a separate text encoder.
    \item A controlled comparison that retrains three prior tokenizers with the same language model, 3D pose data, and back-translation models, in which \paperTitleShort{} achieves state-of-the-art back-translation on How2Sign, CSL-Daily, and Phoenix-2014T.
    \item Ablations showing that a tokenizer that encodes and decodes motion more faithfully does not guarantee better signing from text.
    \item To our knowledge, the first controlled study of how token-based \ac{slg} scales with language-model size and training data, where generation improves up to three billion parameters and pre-training adds further gains.
\end{itemize}
Code, models, and 3D pose data will be released.

\secspace
\section{Related Work}
\label{sec:related}

\begin{figure*}[t]
  \centering
  \includegraphics[width=\textwidth]{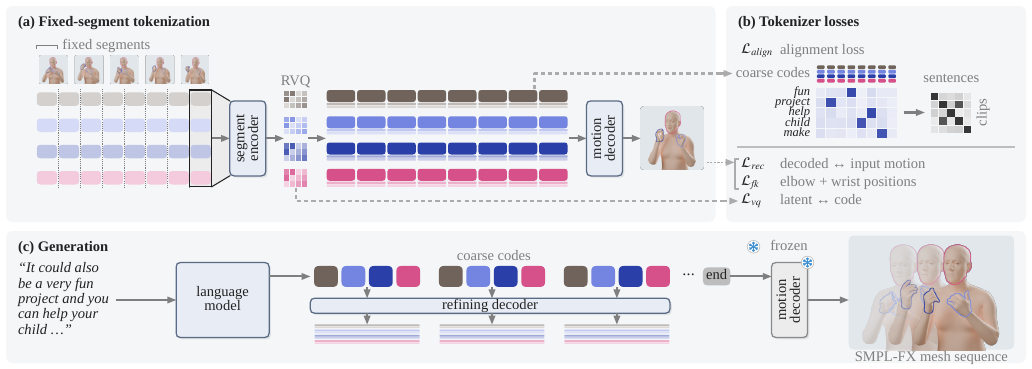}
  \caption{\textbf{\paperTitleShort{} overview.}
  (a) The tokenizer gives each channel (body taupe, hands blue, face red) a coarse code per segment and two refining levels.
  (b) We train it with reconstruction, kinematic, and commitment losses and an alignment loss between the coarse codes and the content words of the sentence.
  (c) The language model writes the length and coarse codes of each segment at one position, and the refining decoder writes their refining codes from the coarse codes and the hidden state of the language model.}
  \label{fig:overview}
\end{figure*}

\nbf{Sign language generation} SOKE~\cite{zuo2025soke} generates signing with motion tokens and a pre-trained language model, as in text-to-motion generation~\cite{jiang2023motiongpt}, and codes the upper body and each hand of SMPL-X with separate codebooks.
Later work adds the face~\cite{symeonidisherzig2026m3t} or masked diffusion~\cite{zuo2026madis}.
Others generate motion continuously, by regression~\cite{saunders2020progressive}, diffusion~\cite{baltatzis2024nsa,yu2026fgdm}, or co-articulation of dictionary signs~\cite{saunders2022signing}, SignSparK fills in signing between sparse keyframes~\cite{low2026signspark}, some systems generate 2D keypoints~\cite{ye2026hybridsign,liu2026signpr}, and parallel work learns from 3D motion fused across views~\cite{muk2026mvsign}.
\paperTitleShort{} uses token-based generation, while scaling to larger language models and more pre-training data than prior methods.

\nbf{Discrete motion tokenization} Most motion tokenizers build on the \ac{vqvae}~\cite{vandenoord2017vqvae}.
Later work adds codebook resets~\cite{zhang2023t2mgpt}, \ac{rvq}~\cite{guo2024momask}, and \ac{fsq}~\cite{mentzer2022finite,symeonidisherzig2026m3t}, and extends it to whole-body motion~\cite{lu2024humantomato} and to tokens per joint~\cite{yuan2024mogents}.
Part-wise tokenizers learn a separate codebook per part of the body~\cite{zou2024parco,liu2024emage,zuo2025soke,titocruz2026signrr}, and in \ac{slg} they follow the parameter groups of SMPL-X, in which the wrist rotation belongs to the body~\cite{zuo2025soke,symeonidisherzig2026m3t,zuo2026madis,liu2026srvq}.
We instead code each wrist with its hand, so that one code holds both handshape and orientation.

\nbf{Residual quantization} Residual quantization~\cite{lee2022rqvae} describes each latent as a sum of codes from successive codebooks.
Neural audio codecs train it with quantizer dropout~\cite{zeghidour2022soundstream} and factorized lookups~\cite{kumar2023dac}.
Methods differ in how they write the levels, with a second model for the refining levels~\cite{guo2024momask,liu2026srvq}, a small decoder for them at each step~\cite{lee2022rqvae,wu2026serv}, the refining levels non-autoregressively~\cite{chen2025valle}, all levels interleaved with a delay~\cite{copet2023musicgen}, or all levels in one sequence~\cite{liu2026unisltp}.
Like~\cite{lee2022rqvae,wu2026serv}, \paperTitleShort{} leaves the refining levels to a refining decoder, and quantizer dropout lets the language model write the coarse codes alone.

\nbf{Text alignment} Previous approaches align tokens with language through segment-aware tokens for translation~\cite{low2025sage} and a contrastive loss between signing and text for retrieval~\cite{cheng2023cico}.
In \ac{slg}, the residual tokenizer of~\cite{liu2026unisltp} aligns its coarse codes with glosses and the sentence, at some cost to reconstruction.
Concurrently, SRVQ~\cite{liu2026srvq} aligns with a separate text encoder, and SignGPT~\cite{li2026signgpt} aligns with the input embeddings of Llama but pools its codes over the whole sentence.
Closest to our work is the recent SeRV~\cite{wu2026serv}, which uses a separate text encoder to align its coarse codes with the sentence and its full latent with words, and which we reimplement as a baseline.
We instead adapt the loss of~\cite{cheng2023cico} to align only the coarse codes with individual words in the input embeddings of a language model, without glosses or a separate text encoder.

\nbf{Scaling and evaluation} Prior \ac{slg} work adds a single larger dataset~\cite{yin-etal-2024-t2s}, trains jointly on the benchmarks of several languages~\cite{zuo2025soke}, or scales a model that generates without tokens~\cite{fang2024signllm}.
Outside \ac{slg}, sign language translation scales both model and data~\cite{zhang2024scaling}, and ScaMo studies how token-based generation of general human motion scales with model size, vocabulary, and data~\cite{lu2025scamo}.
To our knowledge, we present the first such study for token-based \ac{slg}, varying language-model size and pre-training data with the tokenizer design fixed.
Published systems also differ in their 3D pose data~\cite{forte2023sgnify,yu2024signavatars,zuo2024spoken2sign,baltatzis2024nsa,zuo2025soke,symeonidisherzig2026m3t} and evaluation protocols~\cite{hong2026conditional,cory2026backtranslation2,zuo2026madis}, so reported numbers are hard to compare, and we score all methods under one protocol.

\secspace
\section{Method}
\label{sec:method}

Given a sentence $\mathbf{w}$, \paperTitleShort{} generates SMPL-FX motion with a tokenizer, a language model that writes only the coarse codes, and a refining decoder that writes the rest (Fig.~\ref{fig:overview}).

\secspace
\subsection{Motion Representation}
\label{sec:method:prelim}

\nbf{Motion} We represent the body with SMPL-FX~\cite{symeonidisherzig2026m3t}, which replaces the head of SMPL-X~\cite{pavlakos2019expressive} with FLAME~\cite{li2017learning} to retain facial expressions and mouthings, the mouth shapes of spoken words.
We divide the parameters of a sequence of $T$ frames into channels $\stream \in \mathcal{C} = \{b, l, r, f\}$ for the body, the left hand, the right hand, and the face, where $\mathbf{X}^\stream \in \reals{T \times D_\stream}$ denotes the sequence of one channel and $\mathbf{X}$ that of all channels.
Whereas SMPL-X groups the wrist rotation with the body, we assign each wrist to its hand channel, so one code holds the handshape and the wrist rotation, which together with the arm sets the orientation of the hand~\cite{sandler2012phonological}.

\secspace
\subsection{Segment Encoder and Decoder}
\label{sec:method:chunks}

We cut every clip into $J$ segments of five frames at 25 frames per second, except possibly a shorter last one, and share the cuts across all channels, so one language-model position holds the codes of all channels for the same stretch of time.
For each channel, an MLP embeds every frame, and we project the frames of a segment onto the first four cosine bases over its duration~\cite{mao2019trajectory}, so the latent $\mathbf{h}^\stream_j$ of segment $j$ depends on its frames alone and the encoder accepts segments of any length.
The motion decoder mixes neighboring segment latents with dilated convolutions, so consecutive segments join smoothly.
Tokenizers for text, speech, video~\cite{pagnoni2025blt,hwang2025hnet,zheng2026varstok,yan2025elastictok}, and sign language~\cite{yin-etal-2024-t2s,feng2026qbridgenet,kim2026blanc} increasingly set their token boundaries from the content, but segments cut at sign boundaries and learned cuts gain little over our fixed segments.
In an otherwise identical tokenizer, they reach a mean back-translation BLEU-4 over the three benchmarks of Sec.~\ref{sec:exp:data} of 6.50 and 6.01, against 6.65 and 7.08 for fixed segments.

\secspace
\subsection{Residual Tokens}
\label{sec:method:residual}

A single code per segment and channel leaves little room for fast changes of the handshape and the mouth, so we add two refining levels by residual quantization~\cite{lee2022rqvae,zeghidour2022soundstream,guo2024momask}.
For levels $k = 0, 1, 2$, level $0$ quantizes the segment latent and each refining level quantizes what the previous levels left,
\begin{equation}
  \mathbf{r}^{(0)} = \mathbf{h}^\stream_j, \qquad
  \mathbf{q}^{(k)} = Q_k\big(\mathbf{r}^{(k)}\big), \qquad
  \mathbf{r}^{(k+1)} = \mathbf{r}^{(k)} - \mathbf{q}^{(k)},
  \label{eq:residual}
\end{equation}
and the motion decoder receives the sum of the levels.
Each quantizer $Q_k$ has its own codebook, projects its input to eight dimensions, and looks up the nearest code by cosine similarity~\cite{kumar2023dac,yu2022vitvqgan}.
The first level, $Q_0$, yields the coarse code $z^\stream_j$.
We train with quantizer dropout~\cite{zeghidour2022soundstream}, decoding a clip from its coarse codes alone with probability 0.75, from the coarse codes and the first refining level with probability 0.09, and from all three with probability 0.16.
Decoding mostly from the coarse codes alone forces them to carry the motion of a segment on their own and leaves only detail to the refining levels.
The coarse codes, written from text, thus decide the sign, and the refining codes add its detail.

\secspace
\subsection{Word Alignment}
\label{sec:method:text}

Codes learned only from reconstruction are not tied to the words of the sentence, which makes them harder to predict from text.
In sign language translation, distinct signs receive similar features unless training separates them~\cite{ye2024signcl}.
 Following SpeechTokenizer~\cite{zhang2024speechtokenizer}, which supervises only the first level of a residual speech codec with the content of speech, we align the coarse codes with the words of the sentence through a contrastive loss~\cite{cheng2023cico}.
The loss acts only on the coarse codes, which the language model writes, so the refining levels remain free to add detail.
Word embeddings come from the frozen input embedding table of Llama 3.2 1B~\cite{grattafiori2024llama3}, so the alignment covers all three written languages and needs no separate text encoder.
We keep only the content words of the sentence, which carry meaning rather than grammar~\cite{wong2024sign2gpt}, and treat them as an unordered bag, since the sign order differs from the word order.
Segment $j$ is represented by the concatenation $\mathbf{u}_j$ of the coarse code vectors of its four channels and each word $w_m$ by its input embedding $\mathbf{e}_m$.
Linear projections map both into a joint space, where we aggregate the cosine similarities $s_{jm}$ between the $J$ segments of a clip $\mathbf{X}$ and the $M$ words of a sentence $\mathbf{w}$ in both directions,
\begin{equation}
  \begin{aligned}
  S_{\text{v}}(\mathbf{X}, \mathbf{w}) &= \tfrac{1}{J} \textstyle\sum_{j} \sum_{m} \operatorname{softmax}_m\big(s_{jm} / \tau\big)\, s_{jm}, \\
  S_{\text{t}}(\mathbf{X}, \mathbf{w}) &= \tfrac{1}{M} \textstyle\sum_{m} \sum_{j} \operatorname{softmax}_j\big(s_{jm} / \tau\big)\, s_{jm},
  \end{aligned}
  \label{eq:cico_score}
\end{equation}
with a fixed temperature $\tau = 0.07$.
$S_{\text{v}}$ averages over segments, each attending to the words it expresses, and $S_{\text{t}}$ over words, each attending to the segments that express it.
Within a batch of $N$ clips and sentences, the loss from clips to sentences is
\begin{equation}
  \mathcal{L}_{\rightarrow}(S) = -\frac{1}{N} \sum_{i=1}^{N} \log \frac{\sum_{i' \in \mathcal{P}_i} \exp\big(\kappa\, S(\mathbf{X}_i, \mathbf{w}_{i'})\big)}{\sum_{i'=1}^{N} \exp\big(\kappa\, S(\mathbf{X}_i, \mathbf{w}_{i'})\big)},
  \label{eq:infonce}
\end{equation}
where $\mathcal{P}_i$ holds the sentences that share their content words with the sentence of clip $i$, since the benchmarks repeat sentences, and $\kappa$ is a learned scale.
The alignment loss $\mathcal{L}_{\text{align}}$ averages $\mathcal{L}_{\rightarrow}$ and the analogous loss from sentences to clips $\mathcal{L}_{\leftarrow}$, each applied to both $S_{\text{v}}$ and $S_{\text{t}}$.

\secspace
\subsection{Tokenizer Training}
\label{sec:method:training}

We train the tokenizer end to end with
\begin{equation}
  \mathcal{L}_{\text{tok}} = \mathcal{L}_{\text{rec}} + \lambda_{\text{vq}}\, \mathcal{L}_{\text{vq}} + \lambda_{\text{align}}\, \mathcal{L}_{\text{align}} + \lambda_{\text{fk}}\, \mathcal{L}_{\text{fk}},
  \label{eq:tok_loss}
\end{equation}
where $\mathcal{L}_{\text{rec}}$ is a smooth-$\ell_1$ reconstruction loss on normalized parameters, $\mathcal{L}_{\text{vq}}$ the commitment loss, and the weights $\lambda$ balance the terms.
The kinematic loss $\mathcal{L}_{\text{fk}}$~\cite{kim2026blanc} supervises the positions of the elbows and wrists, computed by forward kinematics, since small rotation errors of the shoulders and elbows add up along the arm.
We then freeze the tokenizer and train the language model.

\secspace
\subsection{Language Model}
\label{sec:method:generation}

We extend Llama~\cite{grattafiori2024llama3} with one input embedding table and one output head for each channel and for the segment length, and initialize the motion embeddings from the tokenizer codebooks.
Given a sentence $\mathbf{w}$, the language model writes only the coarse codes, at one position per segment via multi-head decoding~\cite{zuo2025soke}.
Each position holds a length code $d_j$ and the coarse codes $z^\stream_{j}$ of the four channels.
The input to each position is the sum of the embeddings of its codes, each scaled by a learned weight.
From one hidden state, the output heads predict the length and the coarse codes of the next position independently.
We keep the length code so that the same model also accepts variable-length segments.
A two-layer refining decoder~\cite{lee2022rqvae} then writes the refining codes of each segment from its length, its coarse codes, and the hidden state $\mathbf{g}_j$ after the language model reads them,
\begin{equation}
  p(\mathbf{Z} \mid \mathbf{w}) = \prod_{j=1}^{J} p\big(\mathbf{a}_j \mid \mathbf{a}_{<j}, \mathbf{w}\big)\, p\big(\mathbf{y}_j \mid \mathbf{g}_j, \mathbf{a}_j\big),
  \label{eq:chunk_ar}
\end{equation}
where $\mathbf{Z}$ holds all codes, $\mathbf{a}_j$ the length and the four coarse codes of segment $j$, and $\mathbf{y}_j$ its refining codes.
We train the language model and the refining decoder jointly with the negative log-likelihood of Eq.~\eqref{eq:chunk_ar}, and at inference the frozen motion decoder turns the summed codes into motion.

\secspace
\section{Experimental Setup}
\label{sec:exp}

\begin{table*}[t]
    \centering
    \scriptsize
    \setlength{\tabcolsep}{1.5pt}
    \newcommand{\gr}[1]{\textcolor{black!55}{#1}}
    \newcommand{\best}[1]{\textbf{#1}}
    \newcommand{\second}[1]{\underline{#1}}
    \caption{\textbf{Comparison under a shared protocol.}
    With the original backbone, each method uses the model of its paper, and SignSparK and MaDiS are the released models trained on their own 3D pose data.
    With the shared backbone, we retrain every tokenizer on our 3D pose data with Llama-1B, and \paperTitleShort{}-3B with Llama-3B.
    The same BT models, Uni-Sign~\cite{li2025unisign} and SLT~\cite{camgoz2020sign,low2026signspark}, score all methods.}
    \label{tab:main}
    \begin{tabular}{l l ccccc ccccc ccccc}
        \toprule
        & & \multicolumn{5}{c}{How2Sign (\acs{asl})} & \multicolumn{5}{c}{CSL-Daily (\acs{csl})} & \multicolumn{5}{c}{Phoenix-2014T (\acs{dgs})} \\
        \cmidrule(lr){3-7}\cmidrule(lr){8-12}\cmidrule(lr){13-17}
        & & \multicolumn{2}{c}{BLEU-4 $\uparrow$} & \multicolumn{2}{c}{DTW-PA-JPE $\downarrow$} & FACE- & \multicolumn{2}{c}{BLEU-4 $\uparrow$} & \multicolumn{2}{c}{DTW-PA-JPE $\downarrow$} & FACE- & \multicolumn{2}{c}{BLEU-4 $\uparrow$} & \multicolumn{2}{c}{DTW-PA-JPE $\downarrow$} & FACE- \\
        \cmidrule(lr){3-4}\cmidrule(lr){5-6}\cmidrule(lr){8-9}\cmidrule(lr){10-11}\cmidrule(lr){13-14}\cmidrule(lr){15-16}
        Method & Backbone & Uni-Sign & SLT & Body & Hands & VPE $\downarrow$ & Uni-Sign & SLT & Body & Hands & VPE $\downarrow$ & Uni-Sign & SLT & Body & Hands & VPE $\downarrow$ \\
        \midrule
        \gr{Ground-truth motion} & -- & \gr{12.5} & \gr{3.48} & -- & -- & -- & \gr{22.7} & \gr{6.99} & -- & -- & -- & \gr{19.0} & \gr{15.0} & -- & -- & -- \\
        \gr{Mean pose} & -- & \gr{0.10} & \gr{0.84} & \gr{7.68} & \gr{2.11} & \gr{2.54} & \gr{0.04} & \gr{0.20} & \gr{7.92} & \gr{1.75} & \gr{2.15} & \gr{0.00} & \gr{0.80} & \gr{5.57} & \gr{1.26} & \gr{3.23} \\
        \gr{Ground truth of another sentence} & -- & \gr{0.63} & \gr{0.53} & \gr{12.1} & \gr{2.90} & \gr{3.55} & \gr{0.39} & \gr{0.17} & \gr{10.9} & \gr{2.16} & \gr{3.15} & \gr{0.78} & \gr{1.21} & \gr{7.87} & \gr{1.63} & \gr{4.62} \\
        \midrule
        \multicolumn{17}{l}{\emph{Original backbone}} \\
        SOKE~\cite{zuo2025soke} & mBART & 0.93 & 1.06 & 17.3 & 4.18 & 3.18 & 0.30 & 0.00 & 17.8 & 2.96 & 2.73 & 3.17 & 5.54 & 8.49 & 1.91 & 4.96 \\
        SeRV~\cite{wu2026serv} & Hier.\ transformer & 1.08 & 1.73 & 10.7 & 2.50 & 3.04 & 1.13 & 2.24 & 9.17 & 1.85 & 2.61 & 7.10 & 10.2 & 6.41 & 1.35 & 3.98 \\
        SignSparK~\cite{low2026signspark} & Flow matching & 0.78 & 0.71 & 9.94 & 2.47 & 3.22 & 0.24 & 0.20 & 9.65 & 2.08 & 2.85 & 0.35 & 1.18 & 7.43 & 1.62 & 5.41 \\
        MaDiS~\cite{zuo2026madis} & Masked diff.\ & 1.00 & 0.94 & 9.87 & 2.28 & \best{2.71} & 4.82 & 4.28 & 8.35 & 1.61 & \best{2.27} & 5.80 & 10.9 & 6.83 & 1.41 & 4.62 \\
        \midrule
        \multicolumn{17}{l}{\emph{Shared backbone}} \\
        SOKE~\cite{zuo2025soke} & Llama-1B & 1.51 & 2.39 & \second{8.86} & 2.20 & 2.89 & 2.48 & 4.54 & 7.96 & 1.47 & 2.53 & 6.08 & 11.8 & 5.84 & 1.26 & 3.88 \\
        M3T~\cite{symeonidisherzig2026m3t} & Llama-1B & 1.53 & 2.26 & \best{8.24} & \best{2.06} & \second{2.83} & 2.41 & 4.05 & \second{7.81} & 1.48 & \second{2.52} & 5.68 & 11.0 & \second{5.77} & \second{1.21} & 3.99 \\
        SeRV~\cite{wu2026serv} & Llama-1B & 1.62 & 2.27 & 8.89 & \best{2.06} & 2.87 & 2.82 & 3.99 & 7.89 & 1.45 & \second{2.52} & 9.20 & 11.8 & \best{5.71} & \best{1.20} & \best{3.77} \\
        \rowcolor{black!6} \paperTitleShort{}-1B (ours) & Llama-1B & \second{2.36} & \second{2.91} & 8.91 & 2.10 & 2.94 & \second{7.00} & \second{6.27} & 7.82 & \second{1.43} & 2.53 & \second{11.0} & \second{15.5} & 5.98 & 1.26 & 3.92 \\
        \rowcolor{black!6} \paperTitleShort{}-3B w/ pre-training (ours) & Llama-3B & \best{4.71} & \best{3.80} & 9.02 & \second{2.09} & 2.92 & \best{11.9} & \best{6.95} & \best{7.77} & \best{1.39} & 2.54 & \best{13.5} & \best{16.5} & 5.92 & 1.25 & \second{3.82} \\
        \bottomrule
    \end{tabular}
\end{table*}

We compare with prior methods under a shared protocol (Sec.~\ref{sec:results:main}), ablate each design choice (Sec.~\ref{sec:results:ablations}), and scale the language model and data (Sec.~\ref{sec:results:ladder}).

\secspace
\subsection{Data}
\label{sec:exp:data}

We evaluate generation on How2Sign~\cite{duarte2021how2sign} for \ac{asl}, CSL-Daily~\cite{zhou2021improving} for \ac{csl}, and Phoenix-2014T~\cite{camgoz2018neural} for \ac{dgs}, with their official splits.
For pre-training, we train the language model on the benchmark training splits together with four large corpora that we do not evaluate on, BOBSL~\cite{albanie2021bbc}, CSL-News~\cite{li2025unisign}, YouTube-SL-25~\cite{tanzer2024youtube}, and the Public DGS Corpus~\cite{hanke2020dgskorpus}.
 We fit all clips, including the corpora, with SMPL-FX~\cite{symeonidisherzig2026m3t} by one pipeline, whose 3D pose data match the video more closely than those of SOKE~\cite{zuo2025soke} in most comparisons, and on SOKE's 3D pose data \paperTitleShort{} also outperforms SOKE's tokenizer.
With the same Llama-1B language model on SOKE's data, \paperTitleShort{}-1B reaches 1.00, 7.46, and 10.2 Uni-Sign BT BLEU-4 against 0.76, 2.41, and 3.64 for SOKE's tokenizer.

\secspace
\subsection{Metrics}
\label{sec:exp:metrics}
\label{sec:results:bt}
\label{sec:results:cuts}

\nbf{Back-translation (BT)} We translate generated motion back to text with two models and report the BLEU-4~\cite{papineni2002bleu,post2018sacrebleu} of each.
Uni-Sign BT uses the Uni-Sign architecture~\cite{li2025unisign} and reads 2D keypoints projected from the meshes in one fixed view per benchmark.
We fine-tune it for \ac{asl} and \ac{csl} and train it from scratch on the Public DGS Corpus and Phoenix-2014T for \ac{dgs}.
SLT BT is a Sign Language Transformers model~\cite{camgoz2020sign} trained and released with SignSparK~\cite{low2026signspark}.
It is saturated, as \paperTitleShort{}-3B with pre-training already matches or exceeds its score for ground-truth motion on all three benchmarks (Tab.~\ref{tab:main}), whereas Uni-Sign BT keeps ground truth well above every method.
SLT BT also recalls training sentences, returning a training sentence for 56.5\% of the ground-truth test clips of CSL-Daily, against 2.4\% for Uni-Sign BT, although only 0.2\% of the test sentences occur in training.
We therefore rank all methods by Uni-Sign BT and report joint and face errors alongside.

\nbf{Joint and face error} We align generated and reference sequences by \ac{dtw}.
DTW-PA-JPE follows the evaluation code of SOKE~\cite{zuo2025soke}, which aligns each pair of frames by Procrustes analysis and sums the joint error in meters over the alignment path.
Like prior work, we report this sum, which also grows with the length of the path~\cite{liu2026srvq}.
FACE-VPE is the mean error of the FLAME face vertices in millimeters, with the body in its rest pose.
A sentence can be signed with different signs, orders, and speeds~\cite{stamp2014lexical,johnston2007real}, so a joint error against one reference penalizes valid signing.
A constant mean pose achieves the lowest face errors and among the lowest body errors in Tab.~\ref{tab:main}, and scores about as well as most recent methods in Tab.~\ref{tab:published}, yet back-translates close to zero.
These errors thus barely separate methods and do not reward signing the content of the sentence, which back-translation does.
The face error also favors stillness, since the mean pose and MaDiS, which is trained without detailed faces, score lowest on How2Sign and CSL-Daily (Tab.~\ref{tab:main}).
For the tokenizers, we encode and decode every test clip and report the PA-MPJPE of the body and the hands and the PA-MPVPE of the face with the evaluation code of SOKE~\cite{zuo2025soke}, and the Uni-Sign BT BLEU-4 of the reconstructions.

\secspace
\subsection{Baselines}
\label{sec:exp:baselines}
Under the shared protocol, the same two BT models score every method.
To isolate the tokenizer, we retrain the tokenizers of SOKE~\cite{zuo2025soke}, M3T~\cite{symeonidisherzig2026m3t}, and SeRV~\cite{wu2026serv} on our 3D pose data and pair each with our language model, fine-tuned with the same recipe (Sec.~\ref{sec:exp:impl}).
Neither M3T nor SeRV releases code, so we reimplement both from their papers, apply SeRV to our full pose including the face, and replace its T5 text encoder with the multilingual mT5~\cite{xue2021mt5} so it covers all three languages.
We also run SOKE and SeRV with the language models of their papers.
M3T builds on the same mBART backbone as SOKE, so we do not repeat this setting for it.
For SignSparK~\cite{low2026signspark} and MaDiS~\cite{zuo2026madis}, we run the released models, trained on their own 3D pose data, on our test sentences.
As references, Tab.~\ref{tab:main} also lists ground-truth motion, a constant mean pose, and the ground truth of another test sentence.
We name our models by their Llama size and report \paperTitleShort{}-1B, which shares the language model and data of the baselines, and \paperTitleShort{}-3B with pre-training.

\secspace
\subsection{Implementation}
\label{sec:exp:impl}

Each level of the tokenizer has codebooks of 96, 192, 192, and 128 entries for the body, left hand, right hand, and face, and the refining decoder has 9.1 million parameters.
The loss weights in Eq.~\eqref{eq:tok_loss} are $\lambda_{\text{vq}} = 0.02$, $\lambda_{\text{align}} = 0.03$, and $\lambda_{\text{fk}} = 100$, with $\lambda_{\text{fk}}$ warmed up linearly from zero over the first five epochs.
We train our tokenizer and that of SeRV with AdamW~\cite{loshchilov2019adamw} at a learning rate of $2 \times 10^{-4}$ with cosine decay and an effective batch of 1{,}024 clip windows for ten epochs of 204{,}800 windows each.
We train the tokenizers of SOKE and M3T as in their papers.
We fully fine-tune Llama~\cite{grattafiori2024llama3} at 1B, 3B, and 8B parameters on the three benchmarks together for fifty epochs.
We first train the pre-trained variants on the pre-training data for four epochs.
For \paperTitleShort{}, we draw every code by top-$k$ sampling with $k = 50$, and we decode each baseline as its paper does, greedily for SOKE and M3T and by sampling for SeRV.

\secspace
\section{Results}
\label{sec:results}
\begin{table}[t]
    \centering
    \scriptsize
    \setlength{\tabcolsep}{2.4pt}
    \newcommand{\na}{\textcolor{black!55}{--}}
    \newcommand{\gr}[1]{\textcolor{black!55}{#1}}
    \newcommand{\grcite}[1]{{\hypersetup{citecolor=black!55}\textcolor{black!55}{\cite{#1}}}}
    \newcommand{\y}{\checkmark}
    \newcommand{\n}{$\times$}
    \newcommand{\sd}[1]{\textcolor{black!55}{\tiny$\pm$#1}}
    \caption{\textbf{Comparison with published DTW-PA-JPE.}
    Prior results are as reported on their own 3D pose data under the protocol of SOKE~\cite{zuo2025soke}, and \paperTitleShort{}-3B with pre-training uses ours, with the standard deviation over test clips.
    Grey rows use dictionary retrieval.
    $^*$Reimplemented by SOKE.}
    \label{tab:published}
    \begin{tabular}{l c cc cc cc}
        \toprule
        & & \multicolumn{2}{c}{How2Sign} & \multicolumn{2}{c}{CSL-Daily} & \multicolumn{2}{c}{Phoenix-2014T} \\
        \cmidrule(lr){3-4}\cmidrule(lr){5-6}\cmidrule(lr){7-8}
        Method & Multi. & Body & Hands & Body & Hands & Body & Hands \\
        \midrule
        \gr{Mean pose} & & \gr{7.68} & \gr{2.11} & \gr{7.92} & \gr{1.75} & \gr{5.57} & \gr{1.26} \\[-2pt]
         & & \sd{5.34} & \sd{1.40} & \sd{3.29} & \sd{0.70} & \sd{2.45} & \sd{0.54} \\[-1pt]
        \midrule
        Progressive Trans.$^*$~\cite{saunders2020progressive} & \n & 14.2 & 11.6 & 16.0 & 12.9 & 13.7 & 12.0 \\
        Text2Mesh$^*$~\cite{stoll2022there} & \n & 14.0 & 13.5 & 13.5 & 12.1 & 13.5 & 12.1 \\
        T2S-GPT$^*$~\cite{yin-etal-2024-t2s} & \n & 11.5 & 6.39 & 11.9 & 5.93 & 10.4 & 6.47 \\
        S-MotionGPT$^*$~\cite{jiang2023motiongpt} & \n & 11.2 & 4.39 & 10.8 & 3.78 & 9.45 & 3.41 \\
        SOKE (No Dict.)~\cite{zuo2025soke} & \y & 7.91 & 3.10 & 7.58 & 2.17 & 6.16 & 1.85 \\
        \gr{SOKE (Dict.)}~\grcite{zuo2025soke} & \gr{\y} & \gr{6.82} & \gr{2.35} & \gr{6.24} & \gr{1.71} & \gr{4.77} & \gr{1.38} \\
        SignSparK (No KF)~\cite{low2026signspark} & \y & \underline{7.26} & 2.72 & \underline{7.26} & 2.00 & \underline{5.24} & 1.52 \\
        \gr{SignSparK (Retr.)}~\grcite{low2026signspark} & \gr{\y} & \na & \na & \gr{4.87} & \gr{1.37} & \gr{3.68} & \gr{1.18} \\
        M3T~\cite{symeonidisherzig2026m3t} & \y & \textbf{4.28} & \underline{2.28} & \textbf{3.97} & \underline{1.51} & \textbf{3.41} & 1.46 \\
        SRVQ~\cite{liu2026srvq} & \y & \na & \na & 7.61 & 1.54 & 6.00 & \underline{1.35} \\
        \rowcolor{black!6} \paperTitleShort{} (ours) & \y & 9.02 & \textbf{2.09} & 7.77 & \textbf{1.39} & 5.92 & \textbf{1.25} \\[-2pt]
        \rowcolor{black!6} & & \sd{6.01} & \sd{1.28} & \sd{3.17} & \sd{0.55} & \sd{2.50} & \sd{0.49} \\[-1pt]
        \bottomrule
    \end{tabular}
\end{table}

\secspace
\subsection{Comparison with Prior Work}
\label{sec:results:main}

\begin{figure*}[t]
  \centering
  \includegraphics[width=\textwidth]{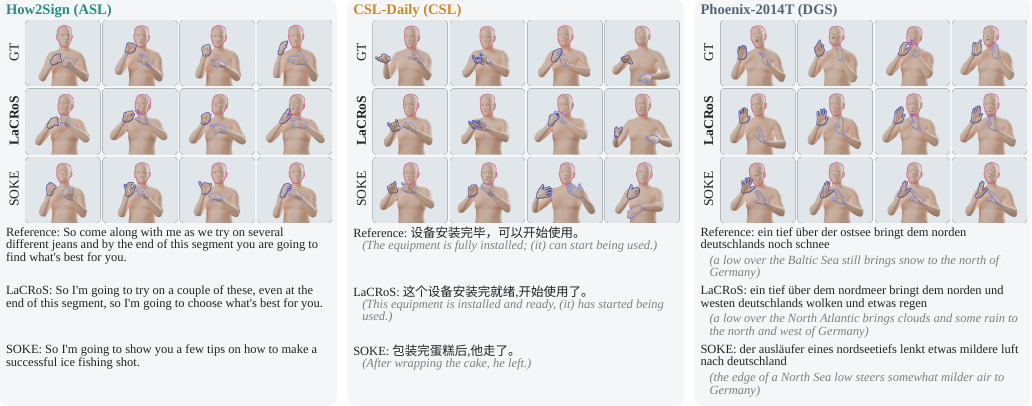}
  \caption{\textbf{Generated signing for one test sentence per benchmark.}
  Rows show the ground truth, \paperTitleShort{}-3B with pre-training, and the baseline that scores highest on that clip.
  We show every method at its own DTW-aligned frame for the same four ground-truth key poses.
  Below each panel are the reference sentence and the Uni-Sign BT back-translations of \paperTitleShort{} and of that baseline.}
  \label{fig:qualitative}
\end{figure*}

\nbf{Shared protocol (Tab.~\ref{tab:main})} Under the shared protocol, \paperTitleShort{}-1B outperforms every prior method in back-translation in all three languages, including the diffusion and flow-matching models of MaDiS and SignSparK, which run on their own 3D pose data.
Against the strongest tokenizer on Llama-1B~\cite{wu2026serv}, it improves Uni-Sign BT BLEU-4 from 1.62 to 2.36 on How2Sign, from 2.82 to 7.00 on CSL-Daily, and from 9.20 to 11.0 on Phoenix-2014T (+46\%, +148\%, and +20\%).
Prior tokenizers~\cite{zuo2025soke,wu2026serv} already score higher on Llama-1B than on their original backbones in every language, and \paperTitleShort{}-1B still leads them there, so its lead does not come from the stronger language model alone.
Greedy decoding, which prior methods use~\cite{zuo2025soke,symeonidisherzig2026m3t}, raises \paperTitleShort{}-1B further to 2.70, 8.19, and 12.0, and \paperTitleShort{}-3B with pre-training to 5.10, 13.5, and 15.2 (Tab.~\ref{tab:scale}).
Figure~\ref{fig:qualitative} shows one test sentence of each benchmark, where \paperTitleShort{} keeps more of the content of the reference, whereas the best-scoring baseline reads fluently but conveys other content.

\nbf{Published results (Tab.~\ref{tab:published})}
We place \paperTitleShort{} and a constant mean pose among the joint errors published in the original papers, each on its own 3D pose data.
The mean pose has lower body and hand errors than four of the published methods on every benchmark, and than SOKE without its dictionary on How2Sign and Phoenix-2014T.
Among methods without retrieval, \paperTitleShort{} has the lowest hand error on all three benchmarks, while M3T reports the lowest body errors and \paperTitleShort{} is higher on the body of How2Sign.

\nbf{Benchmark overlap with training} Near-copies of training sentences inflate back-translation, most of all on Phoenix-2014T, where 5\% of the test sentences appear word for word in training.
There, ground-truth motion scores 33.5 BLEU-4 on the half of the test set closest to training against 7.18 on the other half.
On the half least like training, \paperTitleShort{}-3B with pre-training still leads every baseline in every language, so its gain does not rely on near-copies.

\secspace
\subsection{Tokenizer Analysis}
\label{sec:results:ablations}
\label{sec:results:fidgen}

\begin{table}[t]
    \centering
    \scriptsize
    \setlength{\tabcolsep}{1pt}
    \newcommand{\gr}[1]{\textcolor{black!55}{#1}}
    \newcommand{\sd}[1]{\textcolor{black!55}{\tiny$\pm$#1}}
    \caption{\textbf{Tokenizer reconstruction.}
    Body (B), hand (H), and face (F) errors in millimeters and Uni-Sign BT BLEU-4 of the reconstructions.
     $-$ wrist in hand codes each wrist with the body.
    }
    \label{tab:tokrecon}
    \begin{tabular}{l cccc cccc cccc}
        \toprule
        & \multicolumn{4}{c}{How2Sign} & \multicolumn{4}{c}{CSL-Daily} & \multicolumn{4}{c}{Phoenix-2014T} \\
        \cmidrule(lr){2-5}\cmidrule(lr){6-9}\cmidrule(lr){10-13}
        & B$\downarrow$ & H$\downarrow$ & F$\downarrow$ & BT$\uparrow$ & B$\downarrow$ & H$\downarrow$ & F$\downarrow$ & BT$\uparrow$ & B$\downarrow$ & H$\downarrow$ & F$\downarrow$ & BT$\uparrow$ \\
        \midrule
        \gr{Ground truth} & & & & \gr{12.5} & & & & \gr{22.7} & & & & \gr{19.0} \\
        \gr{Mean pose} & \gr{33.6} & \gr{13.3} & \gr{2.13} & \gr{0.10} & \gr{46.6} & \gr{13.8} & \gr{2.13} & \gr{0.04} & \gr{38.6} & \gr{12.6} & \gr{2.87} & \gr{0.00} \\[-2pt]
         & \sd{10.6} & \sd{1.77} & \sd{0.69} & & \sd{8.28} & \sd{1.77} & \sd{0.56} & & \sd{8.55} & \sd{1.89} & \sd{0.63} & \\[-1pt]
        \midrule
        SOKE~\cite{zuo2025soke} & 23.8 & \textbf{4.31} & \underline{1.46} & 2.18 & 27.8 & \textbf{3.85} & \underline{1.46} & 3.62 & 27.2 & \underline{4.38} & \underline{1.85} & 6.41 \\
        M3T~\cite{symeonidisherzig2026m3t} & \underline{19.7} & \underline{4.39} & 1.60 & \underline{4.02} & 23.7 & \underline{3.91} & 1.61 & \underline{7.73} & 23.0 & 4.49 & 2.37 & 9.74 \\
        SeRV~\cite{wu2026serv} & 20.2 & 6.08 & \textbf{1.31} & 2.68 & \underline{23.5} & 5.39 & \textbf{1.34} & 5.86 & \underline{21.9} & 5.82 & \textbf{1.59} & \underline{10.2} \\
        \rowcolor{black!6} \paperTitleShort{} & \textbf{10.8} & 4.40 & 1.73 & \textbf{7.12} & \textbf{11.8} & 3.97 & 1.70 & \textbf{15.9} & \textbf{12.1} & \textbf{4.36} & 2.33 & \textbf{15.5} \\
        \rowcolor{black!6} & \sd{2.89} & \sd{0.66} & \sd{0.58} & & \sd{1.77} & \sd{0.53} & \sd{0.49} & & \sd{2.09} & \sd{0.60} & \sd{0.51} & \\
        $-$ kin.\ loss & 16.7 & 4.52 & 1.55 & 6.00 & 18.1 & 4.03 & 1.47 & 13.5 & 17.4 & 4.41 & 1.90 & 14.4 \\
        $-$ wrist in hand & 11.8 & 4.09 & 1.72 & 4.98 & 13.5 & 3.67 & 1.74 & 12.7 & 13.7 & 3.98 & 2.39 & 13.9 \\
        \bottomrule
    \end{tabular}
\end{table}

\begin{table}[t]
    \centering
    \scriptsize
    \setlength{\tabcolsep}{3pt}
    \newcommand{\gr}[1]{\textcolor{black!55}{#1}}
    \newcommand{\grcite}[1]{{\hypersetup{citecolor=black!55}\textcolor{black!55}{\cite{#1}}}}
    \caption{\textbf{Ablations of \paperTitleShort{}-1B.}
    Uni-Sign BT BLEU-4 of reconstructed and generated motion.}
    \label{tab:levels}
    \begin{tabular}{l ccc ccc}
        \toprule
        & \multicolumn{3}{c}{Reconstruction $\uparrow$} & \multicolumn{3}{c}{Generation $\uparrow$} \\
        \cmidrule(lr){2-4}\cmidrule(lr){5-7}
        & \acs{asl} & \acs{csl} & \acs{dgs} & \acs{asl} & \acs{csl} & \acs{dgs} \\
        \midrule
        \multicolumn{7}{l}{\emph{Adding components}} \\
        one code per segment and channel & 3.94 & 9.42 & 12.4 & 1.37 & 2.84 & 8.24 \\
        $+$ refining levels & 4.09 & 8.27 & 12.4 & 1.65 & 4.00 & 8.91 \\
        $+$ alignment loss & 4.11 & 8.38 & 12.8 & 2.15 & 4.86 & 10.9 \\
        $+$ wrist in hand channel & 6.00 & 13.5 & 14.4 & 2.18 & 7.21 & 12.3 \\
        \rowcolor{black!6} $+$ kinematic loss (\paperTitleShort{}-1B) & 7.12 & 15.9 & 15.5 & 2.36 & 7.00 & 11.0 \\
        \midrule
        \multicolumn{7}{l}{\emph{Replacing one component of \paperTitleShort{}-1B}} \\
        \rowcolor{black!6} \paperTitleShort{}-1B & 7.12 & 15.9 & 15.5 & 2.36 & 7.00 & 11.0 \\
        wrist $\rightarrow$ body channel & 4.98 & 12.7 & 13.9 & 2.15 & 6.89 & 11.7 \\
        alignment loss $\rightarrow$ none & 6.75 & 16.0 & 14.9 & 1.79 & 5.99 & 10.4 \\
        alignment loss $\rightarrow$ SeRV's & 6.60 & 15.8 & 15.4 & 1.70 & 6.68 & 10.9 \\
        2 $\rightarrow$ 1 refining level, no dropout & 5.77 & 14.6 & 14.7 & 2.20 & 6.56 & 12.0 \\
        2 $\rightarrow$ 4 refining levels & 7.70 & 17.7 & 15.6 & 2.04 & 7.11 & 10.8 \\
        2 $\rightarrow$ 8 refining levels & 8.13 & 18.2 & 15.9 & 1.95 & 5.53 & 9.63 \\
        \bottomrule
    \end{tabular}
\end{table}

\nbf{Components (Tab.~\ref{tab:levels})} From a single code per segment and channel, our four additions together raise generation from 1.37, 2.84, and 8.24 BLEU-4 to 2.36, 7.00, and 11.0 (+72\%, +146\%, and +34\%).
The refining levels and the alignment loss each raise generation in every language at similar or lower reconstruction.
Coding each wrist in the hand channel rather than the body channel then raises generation by 2.35 BLEU-4 on CSL-Daily and 1.40 on Phoenix-2014T, since one code holds the handshape together with the orientation of the hand, and leaves How2Sign unchanged.
The kinematic loss improves reconstruction in every language but lowers generation on CSL-Daily and Phoenix-2014T, and we keep it for the fidelity of the body pose.
With it, the placement of the wrist matters less, since moving the wrist back to the body channel, where SOKE codes it~\cite{zuo2025soke}, changes generation by $-0.21$, $-0.11$, and $+0.7$ BLEU-4.
Even without any alignment, our tokenizer outperforms every baseline on our language model in all three languages (Tabs.~\ref{tab:main} and~\ref{tab:levels}).

\nbf{Word alignment (Tab.~\ref{tab:levels})} The alignment loss makes the coarse codes easier to predict from text, as removing it from \paperTitleShort{}-1B lowers generation by 0.57, 1.01, and 0.60 BLEU-4 at similar reconstruction.
Aligning only the coarse codes outperforms the losses of SeRV as well, which align its coarse codes with the sentence and its full latent with words~\cite{wu2026serv}.
We attribute this to where the loss acts, since quantizer dropout trains the coarse codes to carry the content, whereas SeRV's full latent must also reconstruct motion.

\nbf{Refining levels (Tab.~\ref{tab:levels})} More refining levels reconstruct better, but the gain does not carry over to generation.
Eight refining levels raise the reconstruction BLEU-4 to 8.13, 18.2, and 15.9 yet lower generation BLEU-4 to 1.95, 5.53, and 9.63, below two levels in every language.
A tokenizer with one refining level and no quantizer dropout reconstructs worse from its coarse codes alone on every benchmark, and scores lower in generation on How2Sign and CSL-Daily but higher on Phoenix-2014T.
 Decoded from its coarse codes alone, our tokenizer still back-translates at 2.93, 7.77, and 10.8 BLEU-4.

\nbf{Reconstruction (Tab.~\ref{tab:tokrecon})} Encoded and decoded by our tokenizer, the test clips back-translate far better than with prior tokenizers retrained on our 3D pose data, at 7.12, 15.9, and 15.5 BLEU-4 against at most 4.02, 7.73, and 10.2.
The gain comes mostly from the body, whose error is about half that of the best baseline, since the kinematic loss supervises the positions of the elbows and wrists.
Splicing only our arms and wrists into the reconstructions of the baselines recovers most of the gap.
The hands are on par with the best baseline, and the face is the one channel where our tokenizer trails most baselines.
The kinematic loss accounts for part of this gap, since removing it lowers the face error on every benchmark while raising the body error.
Moving the wrist to the body channel raises the body reconstruction error by 9 to 14\% and lowers the hand error by 7 to 9\%, since the hand codes no longer carry the wrist rotation, trading body for hand error at the same bitrate.

\secspace
\subsection{Scaling Language Model and Data}
\label{sec:results:ladder}
\label{sec:results:rd}

\begin{table}[t]
    \centering
    \scriptsize
    \setlength{\tabcolsep}{3pt}
    \caption{\textbf{Scaling the language model and the data.}
    Pre-train. marks pre-training of the language model on 1.55 million captioned clips and of its tokenizer on 2.01 million clips, and Greedy marks greedy decoding.
    }
    \label{tab:scale}
    \begin{tabular}{l cc ccc ccc}
        \toprule
        & & & \multicolumn{3}{c}{Uni-Sign BT BLEU-4 $\uparrow$} & \multicolumn{3}{c}{SLT BT BLEU-4 $\uparrow$} \\
        \cmidrule(lr){4-6}\cmidrule(lr){7-9}
        Model & Pre-train. & Greedy & \acs{asl} & \acs{csl} & \acs{dgs} & \acs{asl} & \acs{csl} & \acs{dgs} \\
        \midrule
        \paperTitleShort{}-1B & & & 2.36 & 7.00 & 11.0 & 2.91 & 6.27 & 15.5 \\
        \paperTitleShort{}-3B & & & 2.86 & 8.93 & \underline{14.4} & 3.32 & \underline{7.04} & 17.1 \\
        \paperTitleShort{}-8B & & & 2.74 & 9.49 & 13.2 & 3.44 & 6.98 & \textbf{18.0} \\
        \midrule
        \paperTitleShort{}-1B & \checkmark & & 3.45 & 9.04 & 12.0 & 3.17 & 5.99 & 15.6 \\
        \paperTitleShort{}-3B & \checkmark & & \underline{4.71} & 11.9 & 13.5 & \textbf{3.80} & 6.95 & 16.5 \\
        \paperTitleShort{}-8B & \checkmark & & 4.65 & \underline{12.1} & 13.3 & 3.75 & 7.00 & 16.7\\
        \midrule
        \paperTitleShort{}-1B & & \checkmark & 2.70 & 8.19 & 12.0 & 3.25 & 6.94 & 15.2 \\
        \paperTitleShort{}-3B & \checkmark & \checkmark & \textbf{5.10} & \textbf{13.5} & \textbf{15.2} & \underline{3.76} & \textbf{7.87} & \underline{17.8} \\
        \bottomrule
    \end{tabular}
\end{table}

With the tokenizer design and training recipe fixed (Tab.~\ref{tab:scale}), generation improves from one to three billion parameters in every setting.
It then saturates, as \paperTitleShort{}-8B, from Llama 3.1, scores below \paperTitleShort{}-3B in four of the six Uni-Sign BT comparisons, so we build on \paperTitleShort{}-3B.
With pre-training on 1.55 million clips, \paperTitleShort{}-3B doubles the How2Sign score of \paperTitleShort{}-1B to 4.71 and raises CSL-Daily to 11.9.
Pre-training raises the Uni-Sign BT score in every language and at every size, except on Phoenix-2014T at three billion parameters.
On Phoenix-2014T, the three-billion-parameter model without pre-training reproduces more of the test sentences that also occur in training than the model with pre-training, while both score the same on the half of the test set least like training.

\secspace
\subsection{User Study}
\label{sec:results:user}

\begin{figure}[t]
  \centering
  \includegraphics[width=\columnwidth]{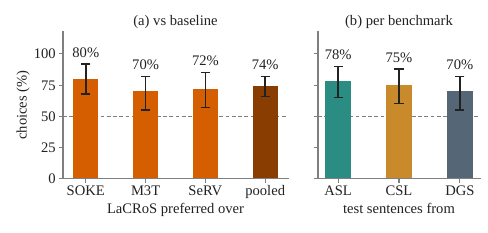}
  \caption{\textbf{User study.}
  Share of comparisons in which participants judge \paperTitleShort{} closer to the reference, (a) against each baseline and pooled and (b) per benchmark.}
  \label{fig:user_study}
\end{figure}

Back-translation and joint errors only approximate how signers perceive generated signing~\cite{hong2026conditional,cory2026backtranslation2}, so 10 participants compare how faithfully \paperTitleShort{}-3B with pre-training and the three baselines on our language model reproduce the reference signing.
Each page shows the ground-truth clip between two generated clips, rendered as meshes, and participants judge which clip's signs match the reference better.
 They find \paperTitleShort{} more faithful in 74\% of comparisons, and 80\%, 70\%, and 72\% against SOKE, M3T, and SeRV (Fig.~\ref{fig:user_study}).

\secspace
\section{Conclusion}
\label{sec:conclusion}

Our results show that a sign token should be judged by how well a language model can predict it from text, not by how well it reconstructs motion.
The alignment loss improves generation at similar reconstruction, whereas additional refining levels improve reconstruction but lower generation.
\paperTitleShort{} follows this principle with residual tokens whose coarse codes are aligned with words.
With a shared language model and 3D pose data, it outperforms prior methods in back-translation for American, Chinese, and German Sign Language, and participants of a user study judge its signs closer to the reference than those of the baselines.
Generation improves from one to three billion parameters and then saturates, and pre-training on 1.55 million clips adds further gains on How2Sign and CSL-Daily.

\ifreview\else
{
    \small
    \section*{Acknowledgements}
    This work was supported by EPSRC grant APP24554 (SignGPT-EP/Z535370/1), EPSRC grant APP78083 (UMCS UKRI3927), and through funding from Google.org via the AI for Global Goals scheme.
    The authors acknowledge the use of resources provided by the Isambard-AI National AI Research Resource (AIRR)~\cite{mcintoshsmith2024isambard}.
    Isambard-AI is operated by the University of Bristol and is funded by the UK Government's Department for Business, Innovation, Science and Trade (DBIST) via UK Research and Innovation; and the Science and Technology Facilities Council [ST/AIRR/I-A-I/1023].
    The authors acknowledge the use of resources provided by the Zenith supercomputer, operated by the University of Cambridge and delivered in partnership with Dell Technologies and AMD.
    Zenith is funded by UK Research and Innovation (UKRI) under the UK AI Research Resource (AIRR; grant ST/Z000890/1), an initiative of the UK Government's Department for Business, Innovation, Science, and Trade (BIST), and the National Compute Resource (NCR; grant UKRI4064) programmes.
    This work reflects only the authors' views, and the funders are not responsible for any use that may be made of the information it contains.
}
\fi

\section*{LLM Usage Statement}
\label{sec:llm}

Claude (Anthropic) was used to write code, edit the paper, and assist with figure design.
Claude and Gemini (Google) were used to produce simulated reviews of drafts.
The authors designed the method and experiments, verified all reported results, and reviewed, verified, and edited all generated outputs, and they take full and sole responsibility for the accuracy, integrity, and scientific content of this paper.

{
    \small
    \bibliographystyle{ieeenat_fullname}
    \bibliography{main}
}

\end{document}